\documentclass{article}
\usepackage[OT1]{fontenc}
\usepackage{microtype,graphicx,booktabs,hyperref}

\usepackage[preprint]{icml2027}
\hypersetup{pdfsubject={Preprint}}
\usepackage{amsmath,amssymb,amsthm}
\newtheorem{proposition}{Proposition}
\icmltitlerunning{From Training to Formulas: Rethinking Linear Probing}
\definecolor{win}{HTML}{005D53}
\definecolor{warm}{HTML}{993411}
\definecolor{ink}{HTML}{203D58}
\newcommand{\markcell}[3]{{\setlength{\fboxsep}{1.45pt}\colorbox{#1}{\textcolor{#2}{\bfseries #3}}}}
\newcommand{\best}[1]{\markcell{win!11}{win}{#1}}
\newcommand{\risk}[1]{\markcell{warm!10}{warm}{#1}}

\newcommand{\head}[1]{\textcolor{ink}{\textbf{#1}}}
\begin{document}
\twocolumn[
\icmltitle{From Training to Formulas: Rethinking Linear Probing}
\begin{icmlauthorlist}
\icmlauthor{Jiahuan Wang}{hit}
\end{icmlauthorlist}
\icmlaffiliation{hit}{Harbin Institute of Technology (Shenzhen)}
\icmlcorrespondingauthor{Jiahuan Wang}{wangjiahuanszhit@163.com}
\icmlkeywords{representation evaluation, model selection, linear probing, transfer learning}
\vskip 0.3in
]
\printAffiliationsAndNotice{}
\suppressfloats[t]
\begin{abstract}
Researchers often train a classifier for every frozen encoder only to keep the ranking. Across 24 encoders and four image classification tasks, ridge regression changes 14.1\% of a trained linear probe's predictions yet recovers the same ordered top three on every task. A single solve gives a median $61.6\times$ speedup on cached features. To isolate what the solve captures, we compare two shortcuts for the same cross-entropy objective. One Newton step from zero recovers the ordered top three on all four tasks. L-BFGS capped at ten iterations does so on one. Median times per head are 4.73\,ms and 39.42\,ms, respectively. We then progressively equalize the singular values of the transformed feature--label association. From image margins we derive bounds on encoder ranks throughout this continuous path. On every fixed panel the leader survives the entire path, even as a third-place finish changes hands.
\end{abstract}

\begin{figure}[t]
\centering
\setlength{\unitlength}{1pt}
\begin{picture}(233,164)
\put(0,0){\includegraphics[width=233pt,height=164pt]{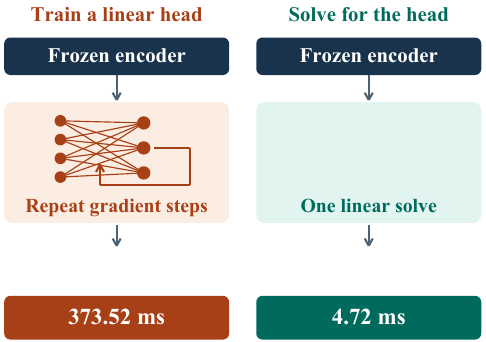}}
\put(177,102){\makebox(0,0){\color{ink}$W=(X^\top X+\lambda I)^{-1}$}}
\put(177,85){\makebox(0,0){\color{ink}$\times\, X^\top Y$}}
\put(56,37){\makebox(0,0){\color{ink}$\hat y=\arg\max_c(x^\top W)_c$}}
\put(177,37){\makebox(0,0){\color{ink}$\hat y=\arg\max_c(x^\top W)_c$}}
\end{picture}
\caption{\textbf{The same encoder comparison with one solve per head.} Both classifiers use the same labeled features and prediction rule. Times are medians over 96 cached comparisons. The speedup in the abstract is the median of 96 paired ratios.}
\label{fig:mot}
\end{figure}

\section{Introduction}
A researcher comparing frozen vision encoders typically trains a linear classifier on each one and ranks the encoders by held-out accuracy \citep{lp,dino}. Once the researcher chooses an encoder, the classifiers have served their purpose. How much of the ordering can we recover without running the full optimization?

Consider two encoders separated by one percentage point. A change of classifier that costs both encoders three points leaves the choice intact. A much smaller change concentrated on the leader can reverse it. The relevant error is the \emph{difference} between the two accuracy shifts. Even the number of images whose labels change can be a poor guide to this quantity.

We test this idea with ridge regression, already used for fast few-shot evaluation in vision transformers \citep{vit}. A single solve replaces the optimization loop in Figure~\ref{fig:mot}. On ImageNet-1K with 20 examples per class, ridge and a trained cross-entropy probe disagree on nearly one in four evaluation images. Both put ConvNeXt-B, Swin-B and ConvNeXt-T first, second and third. The ordered top three agree on the other three tasks as well.

Two shortcuts start from the same cross-entropy objective. We can stop L-BFGS early, or use the gradient and curvature at zero to take one full Newton step. The latter gives a ridge formula with a penalty fixed by the objective. It recovers the trained probe's top three in order on all four tasks. At a budget of ten iterations, L-BFGS does so on just one.

To understand which parts of the solution matter for ranking, we decompose the association between features and labels into directions and strengths. Ridge keeps both. We gradually equalize the strengths while holding the directions fixed. On ImageNet-100, ConvNeXt-T ranks third at both extremes, yet CLIP-L/14 briefly overtakes it in between. We use image margins to locate such fragile comparisons and establish when the leader is safe over a whole interval. This distinction matters whenever a researcher needs a shortlist as well as a winner.

\paragraph{Contributions.}
\begin{enumerate}
\setlength{\itemsep}{2pt}\setlength{\parsep}{0pt}
\item \textbf{Ranking fidelity.} Across 24 encoders, we measure how often a change in image predictions alters the choice of encoder, including close contests.
\item \textbf{Curvature and spectral weighting.} We derive a ridge rule from the first Newton step and compare it with early stopping on the same loss. We then vary singular strengths while fixing the directions.
\item \textbf{Continuous rank bounds.} We turn image margins into bounds on model ranks between sampled exponents. Mean Spearman correlation with the trained probe stays above 0.966 along the entire path.
\end{enumerate}

\section{Related Work}
\paragraph{The target of representation evaluation.}
Feature normalization and optimization can change the ranking of frozen representations \citep{lee}. Domain shift can also change how closely probing tracks fine-tuning \citep{marks}. Transferability estimators such as LogME predict transfer performance from labeled features \citep{logme,stable}. Our reference is the ranking produced by a specified cross-entropy probe on those features.

\paragraph{Closed-form readouts.}
Ridge regression \citep{ridge} serves as a differentiable few-shot solver \citep{meta} and a fast evaluator for vision transformers \citep{vit}. Least-squares probes also provide reference scores for label-free metrics \citep{metrics}. We examine the sensitivity of the reference ranking itself, tracing changes in order back to individual predictions.

\paragraph{Geometry of the classifier.}
The generalized polar decomposition defines a partial isometry under a choice of inner products \citep{higham}. A related whitening and orthogonal alignment step appears in generalized regression for feature selection \citep{huang}. Other work aligns features to a simplex during training \citep{markou}, projects fitted classifiers onto a simplex in continual learning \citep{sezer}, or adjusts singular values of whitened class means to increase separation \citep{anacp}. These constructions motivate two distinct controls here. We change the strength of directions within one metric, then compare equal weighting in two metrics.

\begin{figure*}[t]
\centering\includegraphics[width=\textwidth]{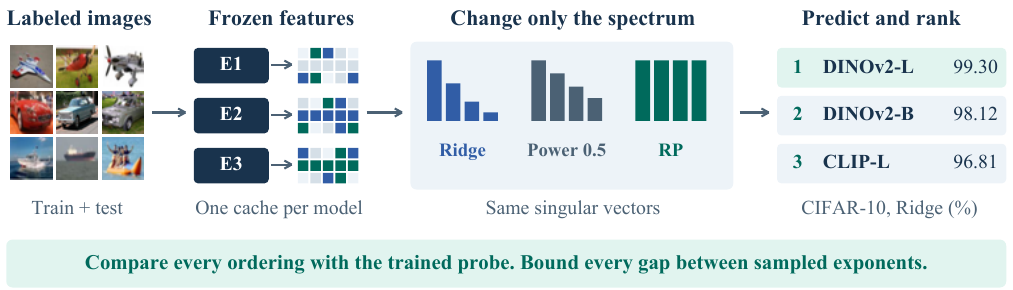}
\caption{\textbf{One feature matrix, a family of rankings.} We repeat the same procedure for each frozen encoder. Training labels determine the association matrix. Raising its nonzero singular values to a common exponent changes the classifier while preserving its directions. We predict held-out labels and rank encoders by accuracy. Bars illustrate the spectral operation. The three scores at right are measured.}
\label{fig:method}
\end{figure*}

\section{From Training to a Spectral Path}
\label{sec:method}
For each encoder, let $X\in\mathbb R^{n\times d}$ contain the training features and $Y\in\mathbb R^{n\times C}$ the one-hot labels. A head $W$ predicts the largest coordinate of $x^\top W$ on a held-out feature $x$. We rank encoders by held-out accuracy (Figure~\ref{fig:method}).

\subsection{From cross-entropy to a single solve}
The reference linear probe (LP) fits a bias-free matrix by minimizing mean cross-entropy plus $\gamma\|W\|_F^2$ with L-BFGS. A least-squares probe instead minimizes
\begin{equation}
 \|XW-T\|_F^2+\lambda\|W\|_F^2,\quad
 T=Y-\mathbf{1}\mathbf{1}^\top Y/n .
\end{equation}
Every task has the same number of training images per class. Centering the labels therefore adds the same offset to every class score and preserves the prediction. Define
\begin{equation}
 S=X^\top X+\lambda I,\qquad G=X^\top T .
\end{equation}
The ridge solution is $L=S^{-1}G$. To see how this solve arises from LP, restrict $W$ to have zero column sum. Subtracting the mean column preserves softmax probabilities and reduces the penalty. For a centered logit vector $u$, the Hessian of log-sum-exp at zero acts as $I/C$. The quadratic expansion of the regularized mean loss, up to a constant, is
\[
 -\langle G,W\rangle_F/n+\|XW\|_F^2/(2nC)+\gamma\|W\|_F^2.
\]
Its minimizer, the full Newton step from zero, is
\begin{equation}
 W_N=C(X^\top X+\lambda_N I)^{-1}G,\quad
 \lambda_N=2nC\gamma .
\end{equation}
The factor $C$ leaves predictions unchanged. The penalty $\lambda_N$ ranges from 0.4 to 40 across tasks. We compare this rule with fixed $\lambda=0.1$. Appendix~\ref{app:newton} separates the penalty difference, nonlinear remainder and solver error.

\subsection{A path from ridge to equal weighting}
Set $B=S^{-1/2}$ and take the compact singular value decomposition
\begin{equation}
 BG=U\operatorname{diag}(s)V^\top,\qquad s_i>0 .
\end{equation}
Each column of $U$ gives a feature direction in the transformed coordinates. The matching column of $V$ describes a contrast among classes. For example, a direction that separates two groups of classes can affect many class scores at once. Its singular value determines how much it contributes relative to the other directions.

We vary this contribution through a single exponent in the following family.
\begin{equation}
\label{eq:path}
\boxed{W_\alpha=BU\operatorname{diag}(s_i^\alpha)V^\top,\quad
0\leq\alpha\leq1.}
\end{equation}
At $\alpha=1$ we recover ridge. At $\alpha=0$ we obtain $BUV^\top$, which we call regularized polar (RP). We use $\alpha$ to study the entire family and apply each value to every encoder. We never choose it separately for any model.

\paragraph{The role of unequal strengths.}
If all active singular values are equal, varying $\alpha$ only multiplies every score by one positive scalar. This includes the rank-one case of binary classification with centered labels. With several unequal singular values, two directions can favor different classes. Reweighting them can then change the predicted label. Whether these changes accumulate into a different ordering is an empirical question.

\subsection{Separating the effect of the metric}
For a positive semidefinite matrix $M$, write $M^{\dagger/2}$ for the square root of its pseudoinverse. Because $S^{1/2}L=BG$, the endpoints obey
\begin{align}
 W_{\rm RP}&=L(L^\top S L)^{\dagger/2},\label{eq:rp}\\
 W_{\rm EP}&=L(L^\top L)^{\dagger/2}.\label{eq:ep}
\end{align}
The second line defines our Euclidean polar (EP) control. Both transform the same ridge head. EP measures the length of a weight vector $w$ by $\|w\|_2$. RP measures its squared length by $\|Xw\|_2^2+\lambda\|w\|_2^2$. Thus RP takes account of the scores the vector produces on training images.

The distinction matters when the labels span more contrasts than the features can express. In our ImageNet-1K panel, 12 encoders have fewer than 999 feature dimensions. The identity $W_{\rm RP}^\top S W_{\rm RP}=VV^\top$ gives a projector onto the active class contrasts, including in this rank-deficient case. Keeping only the positive singular values avoids introducing arbitrary directions to complete a basis.
\section{From Image Margins to Encoder Ranks}
\label{sec:theory}
Suppose two exponents produce the same leading encoder. Its competitors could still overtake it and fall back between the two evaluations. We address this possibility in three steps. We control the change in a pair of class scores, count images whose predictions must remain fixed, and use those counts to bound the ranks of all encoders.

\subsection{Stability of a single prediction}
Write $z=x^\top BU$ and let $m(x)$ be the gap between the two largest ridge scores. Only differences between class scores affect the predicted label. This lets us align the scale of the two heads before comparing them. The positive scalar minimizing $\|S^{1/2}(cW_\alpha-L)\|_F^2$ is
\begin{equation}
 c_\alpha=\frac{\sum_i s_i^{\alpha+1}}{\sum_i s_i^{2\alpha}} .
\end{equation}
Indeed, orthonormality reduces the objective to $\sum_i(c s_i^\alpha-s_i)^2$. The minimizer depends only on training statistics. It leaves the decision rule unchanged.

\begin{proposition}[A fixed exponent]\label{prop:point}
The prediction agrees with ridge whenever
\begin{equation}
 m(x)>\sqrt{2}\left(\sum_i z_i^2
 (c_\alpha s_i^\alpha-s_i)^2\right)^{1/2}.
 \label{eq:point}
\end{equation}
\end{proposition}
\begin{proof}
For any two classes $j,k$, the change in their score difference equals the inner product of the vector with entries $z_i(c_\alpha s_i^\alpha-s_i)$ and $V^\top(e_j-e_k)$, where $e_j$ is a coordinate vector. The latter has norm at most $\sqrt{2}$. Cauchy--Schwarz bounds every change by the right side of \eqref{eq:point}. Under the stated condition no competitor can close the gap to the winner.
\end{proof}

The bound weights each spectral change by the image's own coordinate $z_i$. Even a large change along one direction has little effect on images with small projections onto that direction. A second source of stability is the initial margin. We measure the contribution of the margin by grouping images within each encoder and task.

\subsection{Stability between sampled exponents}
A bound relative to ridge can become loose far from $\alpha=1$. Instead, consider a short interval $I=[b,b+h]$. Divide all scores at $\alpha$ by $s_{\max}^{\alpha}$ and put $t_i=\log(s_i/s_{\max})$. The rescaled scores are
\begin{equation}
 q(\alpha)=z\operatorname{diag}(\exp(\alpha t_i))V^\top .
\end{equation}
Every $t_i$ is nonpositive. This normalization controls the curvature of each component throughout $I$ using only its value at the left endpoint.

\begin{proposition}[An interval]\label{prop:int}
Suppose $q(b)$ and $q(b+h)$ predict the same class. If the smaller of their two winning margins exceeds
\begin{equation}
 \epsilon_I(x)=\frac{\sqrt{2}h^2}{8}
 \left(\sum_i z_i^2 t_i^4 \exp(2b t_i)\right)^{1/2},
 \label{eq:interval}
\end{equation}
the class wins everywhere on $I$.
\end{proposition}
\begin{proof}
Take the difference $g$ between the common winner's score and any rival's. Differentiating twice introduces a factor $t_i^2$ in each coordinate. Since $\exp(\alpha t_i)\leq\exp(b t_i)$, the same norm argument as in Proposition~\ref{prop:point} bounds $|g''|$ by the norm in \eqref{eq:interval} times $\sqrt{2}$. The error of linear interpolation is at most $h^2\sup_I|g''|/8$. The chord joining the two endpoint gaps stays above $\epsilon_I(x)$ by assumption. Hence $g$ stays positive against every rival.
\end{proof}

Halving the interval width reduces the explicit curvature penalty by a factor of four. A failure of the condition leaves the image unresolved. We allow every such image to switch arbitrarily in the next step.

\begin{table*}[t]
\centering
\caption{\textbf{Recovering the trained probe's decisions.} Each accuracy averages 24 encoders. Mean absolute error (MAE) averages the 96 absolute differences from LP in percentage points. Correlations compare the 24 ranks within each task. Last columns count tasks with exact agreement. Shading marks the two endpoints of the same spectral path.}
\label{tab:main}
\begin{tabular*}{\textwidth}{@{\extracolsep{\fill}}lrrrrrrrrrr@{}}
\toprule
&\multicolumn{5}{c}{\head{Top-1 accuracy (\%)}}&\multicolumn{3}{c}{\head{Agreement with LP}}&\multicolumn{2}{c}{\head{Exact}}\\
\cmidrule(lr){2-6}\cmidrule(lr){7-9}\cmidrule(l){10-11}
Head & C10 & C100 & IN-100 & IN-1K & Mean & MAE & $\rho$ & $\tau_b$ & First & Top 3\\
\midrule
LP &94.08&79.43&85.63&68.91&82.01&0.00&1.0000&1.0000&4/4&4/4\\
NCM &84.95&64.14&82.60&65.34&74.26&7.84&.9559&.8527&3/4&1/4\\
EP &93.18&75.57&86.70&65.76&80.30&2.46&.9767&.9071&4/4&3/4\\
\midrule
\best{RP}&93.21&75.44&86.07&67.56&80.57&2.14&.9774&.9112&4/4&4/4\\
\best{Ridge}&93.27&75.46&86.48&67.71&80.73&2.22&.9729&.9090&4/4&4/4\\
\bottomrule
\end{tabular*}
\end{table*}

\subsection{From count intervals to rank bounds}
For encoder $j$, let $\ell_j$ count images with a certified prediction that is correct, and let $u_j$ equal the evaluation size minus the number certified incorrect. The unknown number of correct answers lies in $[\ell_j,u_j]$ for every exponent on this interval. For example, a reference winner with $\ell_1=9{,}800$ beats a rival with $u_2=9{,}799$ even if every unresolved prediction favors the rival.

\begin{proposition}[Ordering a fixed panel]\label{prop:rank}
For $K$ encoders evaluated on the same examples, define
\begin{align}
 a_j &= 1+\#\{k:\ell_k>u_j\},\\
 b_j &= K-\#\{k:u_k<\ell_j\}.
\end{align}
The midrank of encoder $j$ lies in $[a_j,b_j]$. Let $p_j$ be its LP rank minus $\mu=(K+1)/2$. Set
\begin{equation}
 N_I=\sum_{j=1}^K\min\{p_j(a_j-\mu),p_j(b_j-\mu)\}.
\end{equation}
For a nonconstant reference ranking and $N_I>0$, the Spearman correlation throughout $I$ satisfies
\begin{equation}
 \rho(\alpha)\ \geq\
 \frac{N_I}{\|p\|_2\sqrt{K(K^2-1)/12}} .
 \label{eq:rank}
\end{equation}
\end{proposition}
\begin{proof}
Each strict separation of count intervals forces a pairwise order. Counting forced predecessors and successors gives the rank bounds, including for ties. Centering ranks by $\mu$ leaves their inner product with $p$ bounded below by $N_I$. Untied centered ranks have squared norm $K(K^2-1)/12$. Replacing tied ranks by their mean can only decrease this norm. Positivity permits division by the upper bound on the denominator.
\end{proof}

For a particular decision we can use a simpler test. If the LP winner's lower count exceeds every other upper count, it wins throughout $I$. Removing that winner and repeating checks the rest of an ordered shortlist. These statements are conditional on the observed panel and images. They require no independence assumptions about encoders or shared examples. They also let us distinguish a stable first place from a close contest further down the ordering.

\paragraph{Why local counts help.}
A global count of all images that ever switch can give a pessimistic picture. One image may change only near the ridge end and another only near the polar end. Counting both as uncertain everywhere discards information about when each can affect the lead. We therefore compare count bounds within each interval before taking the minimum over intervals. For the same reason, the bound on the mean of several task correlations can exceed the mean of their separate worst cases.

\section{Experiments}
\label{sec:exp}
We compare the rankings, isolate the effect of spectral weighting and measure the cost of recovering the reference decisions.
\subsection{Evaluation protocol}
\paragraph{Encoders and tasks.}
We freeze 24 encoders spanning supervised networks, contrastive learning, self-distillation, masked reconstruction, joint embedding prediction and image--text pretraining. The panel includes ResNets, ConvNeXt, Swin, supervised ViTs, SimCLR, MoCo, DINO, DINOv2, CLIP, MAE and I-JEPA. Each encoder contributes one feature vector per image. Appendix~\ref{app:panel} lists all checkpoints and their measured scores.

We use the complete training and test splits of CIFAR-10 and CIFAR-100 \citep{cifar}. For ImageNet-1K \citep{in} we use 20 labeled training images per class and the full 50,000-image validation set. ImageNet-100 restricts these same splits to 100 classes. The two ImageNet evaluations share images. All accuracy figures use top-1 predictions. The encoder ranking is a retrospective comparison on the stated evaluation split.

\paragraph{Paired comparisons.}
We use the same feature cache, training labels and evaluation order for all heads on each encoder. Features have unit row norm except for MAE, where we standardize each coordinate using training statistics, following the offline option of \citet{mae}. In a diagnostic run, changing this preprocessing raised MAE-H LP accuracy on ImageNet-1K from $10.03\%$ to $54.48\%$. We apply the correction to every MAE head. Appendix~\ref{app:protocol} describes the optimization check.

The reference uses full-batch L-BFGS with a strong Wolfe line search, a limit of 65 iterations and $\gamma=10^{-6}$. We use $\lambda=0.1$ in the summed squared loss for all closed-form spectral heads. As controls, we score the same features with normalized class sums (NCM) and fit the cross-entropy head using 100 Adam steps. We report the mean of task-wise Spearman $\rho$ and Kendall $\tau_b$ across four panels. We also count exact matches of the winner and of the first three positions in order. Midranks handle accuracy ties.

\subsection{Recovery of the reference ranking}
Table~\ref{tab:main} separates three uses of the scores. As an estimate of absolute LP accuracy, ridge is lower by 1.29 percentage points on average. The mean absolute difference is larger at 2.22 points because the signed average hides errors in opposite directions. On ImageNet-100, ridge exceeds LP by 0.85 points on average. On CIFAR-100 it trails by 3.97 points. A researcher who needs a numerical estimate of trained accuracy therefore faces a different problem from one choosing an encoder.

Ridge achieves mean $\rho=0.973$ and recovers two distinct ordered triples. DINOv2-L, DINOv2-B and CLIP-L lead both CIFAR tasks. ConvNeXt-B, Swin-B and ConvNeXt-T lead both ImageNet tasks. A high correlation alone can miss the winner. On ImageNet-100, NCM reaches $\rho=0.972$ yet puts Swin-B ahead of ConvNeXt-B.

\paragraph{What an exact top three leaves out.}
The largest ridge accuracy gap occurs for MAE-H on ImageNet-1K. Its accuracy rises from $54.48\%$ under LP to $63.26\%$ under ridge, moving it from rank 20 to 15. The same head substitution lowers the accuracy of DINO-S by 7.12 points on CIFAR-100. Neither change reaches the first three positions. This illustrates why we report absolute errors alongside the shortlist and the full rank correlation.

\paragraph{Close comparisons and optimizer choice.}
Replacing L-BFGS with Adam preserves all four ordered triples and gives mean $\rho=0.993$. The finer comparisons tell a different story. Among 123 pairs separated by at most one LP accuracy point, Adam preserves 103 strict orders, ridge 95, RP 94, the Newton rule 91 and NCM 77. Ridge preserves 958 of the 981 wider gaps. Thus close pairs account for 28 of the 51 orders that ridge fails to preserve, despite comprising only 11\% of comparisons. These counts describe overlapping pairs.

\begin{figure*}[t]
\centering\includegraphics[width=\textwidth]{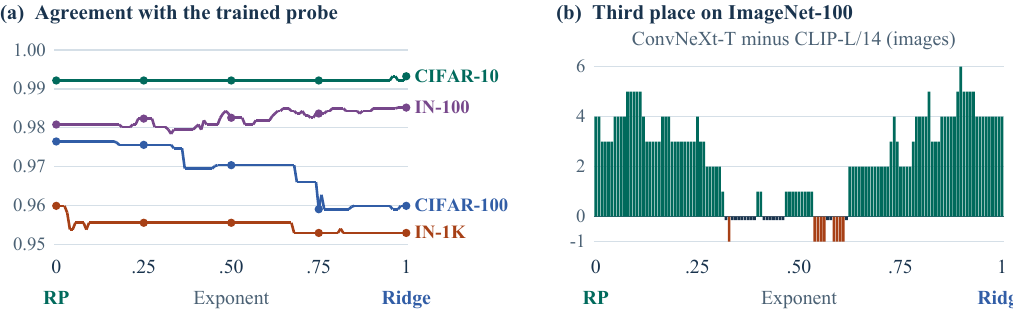}
\caption{\textbf{A stable winner can coexist with a changing shortlist.} (a) Spearman correlation with LP at 129 exponents. Dots show the five planned comparisons. (b) A single extra correct answer for CLIP-L/14 puts it ahead of ConvNeXt-T at nine intermediate points. The two tie at 19 more. Both endpoints favor ConvNeXt-T.}
\label{fig:path}
\end{figure*}

\subsection{Sensitivity to spectral weighting}
We first evaluate the five exponents in Table~\ref{tab:path}. Moving from ridge to RP removes the relative strengths of all active directions in the transformed coordinates. Over the five settings the mean accuracy spans only 0.263 percentage points. The highest accuracy occurs at $0.5$, whereas the highest mean rank correlation occurs at $0$. All five settings recover all four ordered triples.

\begin{table}[t]
\centering
\caption{\textbf{Changing only the singular weights.} Match is the fraction of predictions agreeing with ridge, averaged over encoder--task pairs. Gap is the mean absolute accuracy difference from LP in points.}
\label{tab:path}
\begin{tabular*}{\columnwidth}{@{\extracolsep{\fill}}lrrrr@{}}
\toprule
$\alpha$ & Acc. (\%) & Gap & $\rho$ & Match (\%)\\
\midrule
\head{0 (RP)} &80.571&2.144&.9774&94.34\\
0.25&80.775&2.082&.9765&95.90\\
0.50&80.834&2.093&.9752&97.34\\
0.75&80.824&2.125&.9720&98.69\\
\head{1 (Ridge)}&80.728&2.224&.9729&100.00\\
\bottomrule
\end{tabular*}
\end{table}

The five points miss a local reversal. We subdivide $[0,1]$ into 128 intervals and evaluate all 129 endpoints as a follow-up diagnostic (Figure~\ref{fig:path}). On ImageNet-100, ConvNeXt-T beats CLIP-L/14 by four images at both endpoints. At $\alpha=42/128$ their counts are 4,625 and 4,626. This is enough to change third place. The leading two models remain well separated from both contenders.

\paragraph{Variation across encoders.}
For each encoder we measure the range of its accuracy and its rank across the grid. On CIFAR-10, 22 of 24 encoders keep the same rank at every point. On ImageNet-1K, 18 do. Across all four tasks, 74 of 96 ranks stay fixed and the largest movement is two positions. The largest individual accuracy range is 2.25 points for MAE-L on ImageNet-1K. Thus the small variation in panel averages reflects both substantial individual stability and some cancellation across models.

\paragraph{A continuous check.}
We apply Proposition~\ref{prop:int} on every interval. Each task passes the strict winner test on all 128 intervals. Even the smallest guaranteed lead, on ImageNet-100, is 11 correct answers out of 5,000. Table~\ref{tab:bounds} gives the comparison with the grid. For each interval we average the four lower bounds from \eqref{eq:rank}, then take the smallest average. This yields a lower bound of $0.966$ on the mean correlation at every common exponent. The order of operations matters because the tasks attain their weakest bounds in different intervals.

\begin{table*}[t]
\centering
\caption{\textbf{Checking the gaps between samples.} The prediction columns give the percentage of images that keep their label, averaged over encoders. Grid columns use 129 evaluations. Bounds apply to every exponent. Lead is the minimum certified difference in correct counts between the LP winner and any competitor. The last column counts intervals where the complete ordered triple passes the test.}
\label{tab:bounds}
\begin{tabular*}{\textwidth}{@{\extracolsep{\fill}}lrrrrrrr@{}}
\toprule
&\multicolumn{2}{c}{\head{Stable predictions (\%)}} & \multicolumn{2}{c}{\head{Minimum $\rho$}} &\multicolumn{3}{c}{\head{Ordering over intervals}}\\
\cmidrule(lr){2-3}\cmidrule(lr){4-5}\cmidrule(l){6-8}
Task & Grid & Lower bound & Grid & Lower bound & Lead & Winner & Top 3\\
\midrule
CIFAR-10 &99.420&99.420&.9922&.9891&117&\best{128/128}&128/128\\
CIFAR-100 &90.991&90.988&.9591&.9561&407&\best{128/128}&128/128\\
ImageNet-100 &97.863&97.863&.9785&.9557&11&\best{128/128}&\risk{95/128}\\
ImageNet-1K &89.052&89.041&.9530&.9452&155&\best{128/128}&128/128\\
\bottomrule
\end{tabular*}
\end{table*}

\paragraph{Reading a bound in units of images.}
The tightest winner comparison occurs on ImageNet-100. If we keep only the smallest lower count for ConvNeXt-B over all intervals and the largest upper count of any rival, we get 4,689 and 4,680. Even this coarse comparison secures a nine-image lead. Matching lower and upper counts on the same interval improves the minimum lead to 11. Further down the list, the interval for third place overlaps that for a competitor on 33 segments. At such a segment the test abstains. The grid contains both ties and genuine reversals there.

\subsection{Prediction changes by margin}
\begin{figure}[t]
\centering\includegraphics[width=\columnwidth]{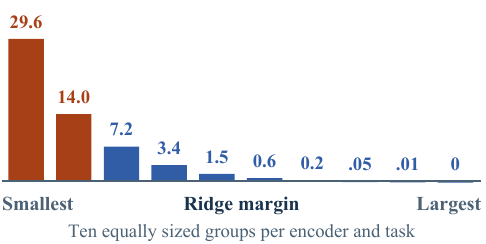}
\caption{\textbf{Where RP changes a ridge prediction.} Each bar shows the percentage of labels that change in one margin decile. The lowest two deciles account for about 77\% of all changes.}
\label{fig:margin}
\end{figure}

RP and ridge disagree on $5.66\%$ of images on average. To locate these changes, we sort each encoder's evaluation images by the ridge margin and form ten equal groups within each task. This avoids comparing score magnitudes across encoders. In the lowest decile $29.60\%$ of predictions change. The rate falls to $1.52\%$ in the fifth group and to zero in the highest group (Figure~\ref{fig:margin}).

The length of the interval matters for the sharpness of the bound. Applying Proposition~\ref{prop:point} directly between the endpoints guarantees agreement on $60.29\%$ of images. Replacing the norm bound with the measured range of the aligned score perturbation raises coverage to $74.72\%$. The interval argument exploits the shorter distance between adjacent exponents. It guarantees a constant prediction throughout the path for $94.328\%$ of images, close to the $94.331\%$ that keep their predictions at all grid points. A single long step loses much of the information that the local margins provide.

\subsection{The effect of the feature metric}
EP and RP both remove singular strengths, but they measure weight lengths differently. On ImageNet-1K, accounting for feature geometry improves mean accuracy by 1.80 points over EP, while on ImageNet-100 it reduces accuracy by 0.63 points. EP also changes third place on ImageNet-100. Across the four tasks the difference in mean $\rho$ is just 0.0007. We therefore see a clearer effect of the metric on individual scores than on the overall ordering.

\begin{figure*}[t]
\centering\includegraphics[width=\textwidth]{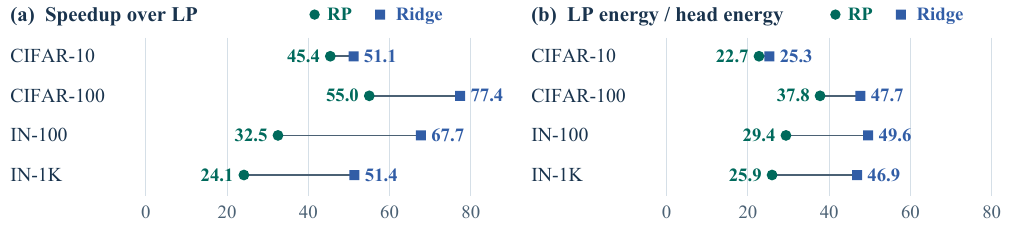}
\caption{\textbf{Savings vary with the task.} Each point is the median paired ratio over 24 encoders on cached features. Higher values indicate larger savings. Ridge gives its largest speedup on CIFAR-100, where the training set contains 50,000 images. The extra decomposition in RP costs more on the 1,000-class task.}
\label{fig:cost}
\end{figure*}

\paragraph{Resampling the evaluation images.}
We draw 1,000 bootstrap samples separately for each task, using the same sampled images for every encoder and head in a draw. We hold the fitted heads fixed and recompute all ranks. The paired 95\% percentile intervals for the RP--EP difference in $\rho$ include zero on all four tasks. For RP versus ridge, the largest change occurs on CIFAR-100, where the difference is $0.0165$ with interval $[0.0026,0.0235]$. The other three intervals include zero (Appendix~\ref{app:boot}).

On ImageNet-100 the LP and RP winners are uniquely defined and agree in $85.5\%$ of draws. Each resample gives a different weight to the images on which the leading encoders disagree. A shift of only a few such images can change the sign of a narrow lead. The interval result holds the images fixed and varies the classifier. The bootstrap holds the classifiers fixed and varies the images. A claim about a new sample needs the second source of uncertainty.

\subsection{Cost of fitting and prediction}
\label{sec:eff}
We measure fitting and prediction on the same resident feature matrices. Each encoder--task combination runs on one of eight dedicated A800 GPUs. We use one warm-up and three timed repetitions in shuffled order. We measure gross board energy using the NVML counter over two repeated windows of at least 1.25 seconds each, reversing the order of the heads. Peak memory is the extra allocation above the live cache.

\begin{table}[t]
\centering
\caption{\textbf{Cost per cached evaluation.} Time includes fit and prediction. Each column reports the median over 96 comparisons. Speed and energy factors use paired LP-to-head ratios.}
\label{tab:cost}
\begin{tabular*}{\columnwidth}{@{\extracolsep{\fill}}lrrr@{}}
\toprule
& LP & Ridge & RP\\
\midrule
Time (ms) &373.52&\best{4.72}&7.89\\
Energy (J) &74.30&\best{1.42}&2.04\\
Peak memory (MiB) &81.46&\best{12.78}&108.16\\
\midrule
Speedup &1.0$\times$&61.6$\times$&37.7$\times$\\
Energy ratio &1.0$\times$&41.3$\times$&29.8$\times$\\
\bottomrule
\end{tabular*}
\end{table}

Ridge has the lowest median time, energy and extra allocation among the three timed heads (Table~\ref{tab:cost}). RP pays for an additional matrix decomposition. It is $37.7\times$ faster than LP, but its median extra allocation exceeds LP's by 26.7 MiB. The relative importance of prediction grows with the number of classes. On ImageNet-1K, prediction alone takes about 5 ms for all three heads, compared with 8.60 ms total for ridge.

Figure~\ref{fig:cost} shows how those costs vary across tasks. A median ratio gives each comparison the same weight. To estimate the cost of running the full panel serially, we also sum the 96 per-head time medians. LP takes 37.13 seconds of device time, ridge takes 0.76 and RP takes 1.20. Summing the corresponding energy estimates gives 7.86, 0.23 and 0.31 kJ. These sums put greater weight on the largest problems.

These timings describe the recurring cost once the features are available. A lab evaluating a new encoder must also run its forward pass. If that costs $F$ and the two heads cost $T$ and $t$, the speedup for that evaluation is $(F+T)/(F+t)$. For repeated analyses of a fixed cache the forward pass is shared. The 129-point sweep and interval checks are research measurements. A user who wants the ridge ranking performs one solve per encoder.

\paragraph{Early stopping versus one solve.}
The Newton rule and early stopping use the same loss, regularizer and starting point. With ten L-BFGS iterations, mean $\rho$ reaches 0.9448 and one task recovers the ordered top three. Newton reaches 0.9698 and recovers all four at about one eighth the median cost (Table~\ref{tab:early}). The difference depends on the task. Newton gains 0.082 in $\rho$ on CIFAR-10, while the ten-iteration probe leads by 0.031 on ImageNet-1K.

\begin{table}[t]
\caption{\textbf{One Newton step versus early stopping.} Median time per cached head, mean correlation with LP (65) and tasks matching its ordered top three. Parentheses give L-BFGS iteration caps. All rows use the same independent timing run.}
\label{tab:early}
\centering\small
\begin{tabular*}{\columnwidth}{@{\extracolsep{\fill}}lrrr@{}}
\toprule
Head & ms & $\rho$ & Top 3\\\midrule
LP (1) &16.76&.9265&0/4\\
LP (2) &16.73&.9265&0/4\\
LP (5) &20.78&.8545&0/4\\
\head{LP (10)}&\head{39.42}&\head{.9448}&\head{1/4}\\
LP (65)&377.15&1.0000&4/4\\\midrule
\best{Newton}&\best{4.73}&\best{.9698}&\best{4/4}\\
Ridge &4.71&.9729&4/4\\
RP &8.01&.9774&4/4\\
\end{tabular*}
\end{table}
\section{What a Probe Ranking Measures}
On ImageNet-1K, ridge and LP agree on $75.81\%$ of labels and all three leading encoders. We can account for this gap exactly. When switching heads, let $g$ be the fraction of images corrected, $\ell$ the fraction newly misclassified and $w$ the fraction switching between two wrong labels. Disagreement $D$ counts all three events, while accuracy changes by $g-\ell$. Thus
\begin{equation}
 D-|\Delta\mathrm{Acc}|=2\min(g,\ell)+w.
\end{equation}
For RP and ridge, predictions differ on $5.66\%$ of images on average, yet the mean absolute accuracy change is only 0.33 percentage points. For ridge and LP the corresponding numbers are $14.06\%$ and 2.22 points. We compute both quantities within each encoder and task before averaging. A small accuracy change can therefore hide substantial turnover even within a single model.

The spectral path holds the directions fixed. Changing the loss can rotate them. The Newton experiment measures agreement with LP directly, while the interval bounds isolate sensitivity to the strengths assigned to those directions.

\paragraph{Choosing one model or ordering three.}
We refit LP, ridge and RP on ten paired, class-stratified training resamples per ImageNet task. Each class contributes 20 draws with replacement from its original 20 examples. Evaluation images and cached transforms stay fixed. Ridge recovers the LP winner in nine draws on ImageNet-100 and all ten on ImageNet-1K. The one miss costs 0.08 LP accuracy points. RP recovers all 20 winners. Each solve recovers the ordered triple in six draws on ImageNet-100 and five on ImageNet-1K. Reweighting the available examples thus affects the shortlist more often than the choice of a single encoder.

The size of a reversal matters alongside its frequency. In the one draw where ridge selects a different leader, the two encoders differ by four correct predictions among 5,000 images. Choosing the runner-up in that draw costs little. A researcher retaining three candidates faces a finer distinction. Even when the same encoder leads, a shift of one correct prediction can change which model reaches the cutoff. The count intervals in Section~4 put both decisions on the same scale by expressing the lead in images.

\section{Conclusion}
A single ridge solve recovered the trained probe's choice on all four panels and in 19 of 20 training resamples. Using the penalty implied by the initial curvature of cross-entropy also recovered all four original top-three rankings. The margin bounds explain how a winner can survive changes in spectral weighting while third place turns on a single image. For encoder selection, the size of the lead tells us something a correlation alone cannot.

\clearpage
\section*{Impact Statement}
Replacing iterative fits can reduce the energy cost of repeated model comparisons on cached features. Selection by aggregate accuracy can obscure differences in which examples a model gets wrong. For deployment, the selected model should be evaluated on the populations and error types relevant to its use.

\bibliography{refs}
\bibliographystyle{icml2027}
\clearpage
\onecolumn
\appendix
\section{From the fitted probe to ridge}\label{app:newton}
\paragraph{An exact decomposition.}
Write $A=X^\top X$ and let $W$ denote the returned LP weights after subtracting the mean column. Let $P$ denote row-wise softmax and $J$ the $n\times C$ array with entries $1/C$. Define the gradient residual $E$ and the nonlinear residual $R$ by
\[
 E=X^\top(P(XW)-Y)/n+2\gamma W,\qquad R=P(XW)-J-XW/C.
\]
For balanced labels $T=Y-J$. Substitution gives $(A+\lambda_N I)W=C(G-X^\top R+nE)$. Subtracting $(A+\lambda_N I)CL$ and dividing by $C$ yields
\[
 \underbrace{W/C-L}_{\Delta}=(A+\lambda_N I)^{-1}
 \left[\underbrace{(\lambda-\lambda_N)L}_{\text{penalty mismatch}}
 -\underbrace{X^\top R}_{\text{softmax remainder}}+
 \underbrace{nE}_{\text{optimization residual}}\right].
\]
The identity holds at any iterate. At the exact optimum $E=0$. At matched penalties the first term disappears. To recover the Newton step directly, the gradient at zero is $-G/n$ and the Hessian on column-centered perturbations $H$ maps $H$ to $AH/(nC)+2\gamma H$. Solving this system gives the update in Section~3. The Newton penalties for CIFAR-10, CIFAR-100, ImageNet-100 and ImageNet-1K are respectively 1, 10, 0.4 and 40.

\paragraph{A decision test.}
For each image, the largest possible change in any pairwise score gap is
$d(x)=\max_c(x^\top\Delta)_c-\min_c(x^\top\Delta)_c$.
A ridge margin greater than $d(x)$ therefore ensures agreement with LP. If $u_j$ is the fraction failing this test for encoder $j$, its accuracy shifts by at most $u_j$. A ridge lead over encoder $k$ larger than $u_j+u_k$ suffices to preserve the pair. This retrospective test uses the fitted weights. The continuous bounds in Section~4 instead compare members of the spectral family using only their scores and the reference ranks.

\subsection{Iteration budgets and training resamples}
\begin{center}
\small
\begin{tabular*}{\linewidth}{@{\extracolsep{\fill}}lrrrrrr@{}}
\toprule
Head & Median backward passes & Accuracy (\%) & $\rho$ C10 & $\rho$ C100 & $\rho$ IN-100 & $\rho$ IN-1K\\\midrule
LP (1)&7&69.68&.8704&.9243&.9372&.9739\\
LP (2)&7&69.68&.8704&.9243&.9372&.9739\\
LP (5)&7&69.05&.5835&.9235&.9372&.9739\\
LP (10)&12&76.85&.9070&.9174&.9704&.9843\\
LP (65)&70&82.01&1.0000&1.0000&1.0000&1.0000\\\midrule
Newton&0&80.04&.9887&.9548&.9826&.9530\\
Ridge&0&80.73&.9933&.9600&.9852&.9530\\
RP&0&80.57&.9922&.9765&.9809&.9600\\\bottomrule
\end{tabular*}
\end{center}
Each cap starts from zero with the default PyTorch L-BFGS evaluation budget and strong Wolfe search. A line search can use several backward passes before the outer solver checks its budget. The first two caps give identical accuracies. At five iterations the drop in mean correlation is concentrated on CIFAR-10. We time the eight heads in shuffled order after warm-up, taking the median of three CUDA event times per cell and then the median across cells. At every one of 1,064 process checks the GPU reported one compute process.

For each seed from 701 through 710, we sample within each class in cache order using a CPU PyTorch generator. All heads and encoders use the same within-class indices. We hold MAE standardization fixed. The mean correlations for ridge and RP are .9758 and .9769 on ImageNet-100 and .9562 and .9644 on ImageNet-1K. The two tasks share images, so the 20 comparisons summarize sensitivity to reweighting the available sample.
\clearpage

\section{Evaluation protocol}\label{app:protocol}
\paragraph{Splits.}
Each CIFAR task uses 50,000 training and 10,000 test examples. For ImageNet-1K we take 20 training and 50 validation examples per class. To reproduce the training draw, sort the class directories, number them from zero, and partition them by index modulo four. Initialize Python's random generator with 42 in each shard. In ascending class order within the shard, sample 20 filenames without replacement from the sorted JPEG filenames. For ImageNet-100 take the first 100 indices of a PyTorch permutation of 1,000 classes with generator seed 751, sort the indices and restrict the same split to those classes. Both panels therefore share examples. Evaluation labels enter only when scoring predictions.

\paragraph{Feature extraction.}
We resize the short edge to 256 by bicubic interpolation and center crop to 224 pixels. For CIFAR we interpolate tensors with unaligned corners and clip to $[0,1]$. ImageNet uses PIL. CLIP uses its own input normalization, SimCLR receives values in $[0,1]$, and the remaining encoders use ImageNet normalization. We freeze each backbone and extract features under bfloat16 autocast, with normalization in single precision. We use pooled features before the classification layer for supervised models and ResNet variants, the pooled representation before the visual projection for CLIP, and the final class token for DINO, DINOv2, MoCo-v3 and MAE transformers. For I-JEPA we average normalized patch features from the online encoder.

\paragraph{Optimization check.}
We start the bias-free LP at zero with an initial step size of one. The original MAE-H run with row normalization stopped after one L-BFGS iteration on ImageNet-1K. We checked this failure against the MAE probing recipe and replaced row normalization for the MAE family with the transform
\[
 x_j\longmapsto (x_j-\mu_j)/\sqrt{v_j+10^{-6}},
\]
where $\mu_j$ and $v_j$ are training-set means and population variances. We store this transform once for every head. The full-batch Adam comparison uses a learning rate of 0.25 for 100 updates. The closed-form heads share a single regularization constant in the summed objective, so the equivalent penalty in a mean loss is $\lambda/n$.

\paragraph{Stable computation of RP.}
Let $S=DD^\top$ be a Cholesky factorization. Write $\mathcal P(A)$ for the product of left and transposed right singular vectors on the positive singular subspace. We implement RP by triangular solves:
\[
 Z=D^{-1}G,\qquad W_{\rm RP}=D^{-\top}\mathcal P(Z).
\]
Indeed $Q=D^{-1}S^{1/2}$ satisfies $QQ^\top=I$. Since $Z=QBG$, the compact SVD gives $\mathcal P(Z)=Q\mathcal P(BG)$ and $D^{-\top}Q=B$. This proves equality with the symmetric construction even when the label contrasts do not have full rank.

\paragraph{Precision and cost.}
The spectral analysis uses double precision and keeps singular values above $\max(d,C)\,\epsilon_{\rm mach}s_{\max}$. The timed implementation uses single precision for the large products and double precision for the small Gram eigensystem, using the same relative rule on eigenvalues. The two cutoffs can differ near zero. Across 1.8 million image--encoder pairs, the timed versions changed 13 predictions for RP and 18 for ridge relative to the double-precision analysis. We use the latter for the path results. The timing environment used PyTorch 2.4.1, CUDA 12.4 and NumPy 1.26.4.

\clearpage
\section{Paired comparisons and sensitivity}\label{app:boot}
A pair of classifiers evaluated on the same images can have strongly correlated errors. For each task, we sample as many image indices as there are evaluation images, uniformly with replacement. We apply a common index draw to every classifier and encoder, recompute each accuracy, assign average ranks to ties and recompute the correlation with the resampled LP ranking. We take differences within each draw. This procedure preserves pairing even when the reference ranking changes.

\begin{table}[h]
\caption{Paired changes in rank agreement and classification accuracy. Each row subtracts the second head from the first. Accuracy differences average over 24 encoders and are in percentage points. Intervals give the 2.5th and 97.5th percentiles of 1,000 resamples (seed 2027).}
\centering\small
\begin{tabular*}{\linewidth}{@{\extracolsep{\fill}}llrrrr@{}}
\toprule
Task & Contrast & $\Delta\rho$ & 95\% interval & $\Delta$ accuracy & 95\% interval\\\midrule
CIFAR-10 & RP $-$ EP & $-0.0009$ & $[-0.0087,+0.0061]$ & $+0.034$ & $[-0.036,+0.099]$\\
CIFAR-10 & RP $-$ Ridge & $-0.0011$ & $[-0.0078,+0.0024]$ & $-0.055$ & $[-0.087,-0.025]$\\
CIFAR-10 & Ridge $-$ EP & $+0.0002$ & $[-0.0054,+0.0078]$ & $+0.090$ & $[+0.032,+0.144]$\\
\addlinespace
CIFAR-100 & RP $-$ EP & $+0.0098$ & $[-0.0033,+0.0150]$ & $-0.130$ & $[-0.261,+0.016]$\\
CIFAR-100 & RP $-$ Ridge & $+0.0165$ & $[+0.0026,+0.0235]$ & $-0.014$ & $[-0.156,+0.153]$\\
CIFAR-100 & Ridge $-$ EP & $-0.0067$ & $[-0.0183,+0.0043]$ & $-0.116$ & $[-0.212,-0.018]$\\
\addlinespace
ImageNet-100 & RP $-$ EP & $-0.0017$ & $[-0.0083,+0.0139]$ & $-0.626$ & $[-0.761,-0.488]$\\
ImageNet-100 & RP $-$ Ridge & $-0.0043$ & $[-0.0083,+0.0052]$ & $-0.408$ & $[-0.477,-0.338]$\\
ImageNet-100 & Ridge $-$ EP & $+0.0026$ & $[-0.0061,+0.0148]$ & $-0.218$ & $[-0.322,-0.108]$\\
\addlinespace
ImageNet-1K & RP $-$ EP & $-0.0043$ & $[-0.0113,+0.0035]$ & $+1.798$ & $[+1.746,+1.847]$\\
ImageNet-1K & RP $-$ Ridge & $+0.0070$ & $[-0.0009,+0.0139]$ & $-0.150$ & $[-0.206,-0.095]$\\
ImageNet-1K & Ridge $-$ EP & $-0.0113$ & $[-0.0139,-0.0052]$ & $+1.948$ & $[+1.885,+2.006]$\\
\addlinespace
\crcr
\bottomrule
\end{tabular*}
\end{table}

The intervals condition on the training draw, checkpoints and fitted heads. They describe variation in evaluation images, including variation in class frequencies. They are pointwise intervals for the reported contrasts. For example, on ImageNet-1K ridge gains nearly two accuracy points over EP while moving farther from the LP ordering. Improving the average score and improving the rank correlation require different patterns of gains across encoders.

\subsection{Checking the intervals between measured exponents}
We evaluate $\alpha=i/128$ for $i=0,\ldots,128$. For each consecutive pair and each image we first check whether the winning labels agree. If they do, we compare the smaller endpoint margin to the interpolation allowance plus $10^{-10}$ for numerical slack. A passing image contributes its known correctness to both count bounds. Every remaining image contributes zero to the lower bound and one to the upper bound. A change between two wrong labels also receives this conservative treatment.

For a candidate winner we compare its lower count to the largest upper count of any competitor \emph{in the same interval}. Taking the minimum of the resulting leads over intervals retains the fact that all encoders use the same exponent. For example, on ImageNet-100, independently taking the lowest winner count and highest rival count gives $4689-4680=9$. Keeping the intervals paired gives 11. Likewise we average the four rank bounds at a common interval before taking the minimum. All checks refer to the fixed evaluation images and the computed feature matrices.

\paragraph{Why intermediate comparisons matter.}
For ConvNeXt-T versus CLIP-L/14 on ImageNet-100, the signed correct-count difference is $+4$ at each endpoint. Across the 129 sampled exponents it is positive 101 times, zero 19 times and negative nine times. At $42/128$ the counts are 4,625 and 4,626. A test of only the two endpoint rankings would miss the reversal. A conservative bound can leave this pair unresolved while establishing that the first-place encoder cannot change.
\clearpage \section{Encoder accuracies and ranks}\label{app:panel}
Entries give accuracy in percent and rank within each column, with ties assigned their average rank. Rows follow LP. Teal marks the leading three positions for each head.\par
\medskip\noindent\textbf{CIFAR-10}\par\smallskip{\small\renewcommand{\arraystretch}{0.90}\noindent\begin{tabular*}{\linewidth}{@{\extracolsep{\fill}}lrrrrrrrr@{}}\toprule Encoder & LP & Rank & Ridge & Rank & RP & Rank & EP & Rank\\\midrule
DINOv2-L/14 & 99.38 & \textcolor{win}{\textbf{1}} & 99.30 & \textcolor{win}{\textbf{1}} & 99.30 & \textcolor{win}{\textbf{1}} & 99.34 & \textcolor{win}{\textbf{1}}\\
DINOv2-B/14 & 98.47 & \textcolor{win}{\textbf{2}} & 98.12 & \textcolor{win}{\textbf{2}} & 98.13 & \textcolor{win}{\textbf{2}} & 97.93 & \textcolor{win}{\textbf{2}}\\
CLIP-L/14 & 97.40 & \textcolor{win}{\textbf{3}} & 96.81 & \textcolor{win}{\textbf{3}} & 96.80 & \textcolor{win}{\textbf{3}} & 96.86 & \textcolor{win}{\textbf{3}}\\
DINOv2-S/14 & 97.05 & 4 & 96.09 & 4 & 96.06 & 4 & 95.88 & 5\\
DINO-B/16 & 96.62 & 5 & 95.97 & 5 & 95.93 & 5 & 96.05 & 4\\
MoCo-v3-B/16 & 96.10 & 6 & 95.79 & 6 & 95.73 & 6 & 95.63 & 6\\
I-JEPA-H/14 & 95.64 & 7 & 95.14 & 7 & 95.15 & 7 & 94.76 & 7\\
ViT-B/16 & 95.63 & 8 & 94.92 & 8 & 94.95 & 8 & 94.66 & 8\\
DINO-S/16 & 95.54 & 9 & 94.00 & 12 & 93.84 & 12 & 93.95 & 12\\
ViT-L/16 & 95.49 & 10 & 94.63 & 9 & 94.68 & 9 & 94.56 & 9\\
ConvNeXt-B & 95.13 & 11 & 94.43 & 10 & 94.37 & 10 & 94.39 & 10\\
CLIP-B/16 & 94.97 & 12 & 94.13 & 11 & 94.16 & 11 & 94.02 & 11\\
ResNet-101 & 94.39 & 13 & 93.76 & 13 & 93.80 & 13 & 93.81 & 13\\
Swin-B & 94.08 & 14 & 93.38 & 14 & 93.40 & 14 & 93.38 & 14\\
CLIP-B/32 & 93.94 & 15 & 92.74 & 15 & 92.73 & 15 & 92.71 & 15\\
ConvNeXt-T & 93.73 & 16 & 92.59 & 16.5 & 92.56 & 17 & 92.42 & 16\\
Swin-T & 92.92 & 17 & 91.94 & 18 & 91.82 & 18 & 91.84 & 18\\
MAE-H/14 & 92.77 & 18 & 92.59 & 16.5 & 92.66 & 16 & 92.37 & 17\\
ResNet-50 & 91.54 & 19 & 90.77 & 19 & 90.66 & 19 & 90.73 & 19\\
MoCo-v2-R50 & 91.42 & 20 & 90.61 & 20 & 90.59 & 20 & 90.41 & 20\\
MAE-L/16 & 90.35 & 21 & 89.47 & 21 & 89.36 & 21 & 89.50 & 21\\
SimCLR-R50 & 90.21 & 22 & 88.79 & 22 & 88.78 & 22 & 88.51 & 22\\
MAE-B/16 & 88.00 & 23 & 86.85 & 23 & 86.55 & 23 & 86.68 & 23\\
ResNet-18 & 87.22 & 24 & 85.60 & 24 & 85.08 & 24 & 85.88 & 24\\
\bottomrule\end{tabular*}\par}
\medskip\noindent\textbf{CIFAR-100}\par\smallskip{\small\renewcommand{\arraystretch}{0.90}\noindent\begin{tabular*}{\linewidth}{@{\extracolsep{\fill}}lrrrrrrrr@{}}\toprule Encoder & LP & Rank & Ridge & Rank & RP & Rank & EP & Rank\\\midrule
DINOv2-L/14 & 93.44 & \textcolor{win}{\textbf{1}} & 91.88 & \textcolor{win}{\textbf{1}} & 91.75 & \textcolor{win}{\textbf{1}} & 91.71 & \textcolor{win}{\textbf{1}}\\
DINOv2-B/14 & 90.52 & \textcolor{win}{\textbf{2}} & 87.60 & \textcolor{win}{\textbf{2}} & 87.56 & \textcolor{win}{\textbf{2}} & 87.65 & \textcolor{win}{\textbf{2}}\\
CLIP-L/14 & 86.01 & \textcolor{win}{\textbf{3}} & 83.22 & \textcolor{win}{\textbf{3}} & 83.23 & \textcolor{win}{\textbf{3}} & 83.52 & \textcolor{win}{\textbf{3}}\\
DINOv2-S/14 & 86.00 & 4 & 80.78 & 5 & 80.76 & 5 & 81.15 & 5\\
DINO-B/16 & 84.86 & 5 & 81.39 & 4 & 81.69 & 4 & 81.67 & 4\\
MoCo-v3-B/16 & 84.20 & 6 & 79.93 & 6 & 79.99 & 6 & 80.04 & 6\\
DINO-S/16 & 82.54 & 7 & 75.42 & 13 & 75.89 & 12 & 76.50 & 12\\
ViT-L/16 & 82.39 & 8 & 79.13 & 7 & 79.05 & 7 & 78.85 & 7\\
ViT-B/16 & 81.21 & 9 & 76.95 & 9 & 77.24 & 9 & 77.01 & 9\\
I-JEPA-H/14 & 81.01 & 10 & 78.45 & 8 & 77.85 & 8 & 77.97 & 8\\
ConvNeXt-B & 80.93 & 11 & 76.51 & 10 & 76.57 & 10 & 76.62 & 10.5\\
CLIP-B/16 & 80.49 & 12 & 75.98 & 11 & 76.10 & 11 & 76.62 & 10.5\\
Swin-B & 78.88 & 13 & 73.97 & 15 & 74.18 & 14 & 73.51 & 17\\
ConvNeXt-T & 78.87 & 14 & 73.86 & 16 & 74.05 & 15 & 74.48 & 14\\
ResNet-101 & 78.77 & 15 & 75.96 & 12 & 75.17 & 13 & 75.43 & 13\\
CLIP-B/32 & 78.27 & 16 & 73.49 & 17 & 73.23 & 17 & 74.16 & 16\\
Swin-T & 77.31 & 17 & 72.11 & 18 & 72.89 & 18 & 72.59 & 18\\
ResNet-50 & 74.97 & 18 & 71.31 & 19 & 71.11 & 19 & 70.54 & 19\\
MAE-H/14 & 74.84 & 19 & 74.08 & 14 & 73.42 & 16 & 74.46 & 15\\
MoCo-v2-R50 & 73.14 & 20 & 69.64 & 20 & 69.41 & 20 & 68.92 & 21\\
MAE-L/16 & 70.78 & 21 & 69.24 & 21 & 68.87 & 21 & 69.25 & 20\\
SimCLR-R50 & 70.74 & 22 & 65.74 & 22 & 65.50 & 22 & 65.40 & 22\\
ResNet-18 & 68.49 & 23 & 61.49 & 24 & 61.88 & 24 & 62.84 & 24\\
MAE-B/16 & 67.68 & 24 & 62.83 & 23 & 63.24 & 23 & 62.86 & 23\\
\bottomrule\end{tabular*}\par}
\clearpage \section{ImageNet accuracies and ranks}
Entries give accuracy in percent and rank within each column, with ties assigned their average rank. Rows follow LP. Teal marks the leading three positions for each head.\par
\medskip\noindent\textbf{ImageNet-100}\par\smallskip{\small\renewcommand{\arraystretch}{0.90}\noindent\begin{tabular*}{\linewidth}{@{\extracolsep{\fill}}lrrrrrrrr@{}}\toprule Encoder & LP & Rank & Ridge & Rank & RP & Rank & EP & Rank\\\midrule
ConvNeXt-B & 93.78 & \textcolor{win}{\textbf{1}} & 93.88 & \textcolor{win}{\textbf{1}} & 93.78 & \textcolor{win}{\textbf{1}} & 94.08 & \textcolor{win}{\textbf{1}}\\
Swin-B & 93.38 & \textcolor{win}{\textbf{2}} & 93.56 & \textcolor{win}{\textbf{2}} & 93.50 & \textcolor{win}{\textbf{2}} & 93.98 & \textcolor{win}{\textbf{2}}\\
ConvNeXt-T & 92.38 & \textcolor{win}{\textbf{3}} & 92.64 & \textcolor{win}{\textbf{3}} & 92.48 & \textcolor{win}{\textbf{3}} & 92.74 & 4\\
ViT-B/16 & 92.18 & 4 & 92.04 & 6 & 91.84 & 7 & 92.28 & 6\\
CLIP-L/14 & 92.06 & 5 & 92.56 & 4 & 92.40 & 4 & 92.78 & \textcolor{win}{\textbf{3}}\\
DINOv2-L/14 & 92.04 & 6 & 92.02 & 7 & 91.78 & 8 & 92.24 & 7\\
Swin-T & 91.86 & 7 & 92.00 & 8 & 91.88 & 6 & 91.84 & 8\\
ViT-L/16 & 91.80 & 8 & 91.46 & 9 & 91.44 & 9 & 91.56 & 9\\
ResNet-101 & 91.66 & 9 & 92.28 & 5 & 92.20 & 5 & 92.64 & 5\\
DINOv2-B/14 & 91.20 & 10 & 90.70 & 10 & 90.40 & 11 & 90.80 & 10\\
ResNet-50 & 90.14 & 11 & 90.66 & 11 & 90.56 & 10 & 90.76 & 11\\
CLIP-B/16 & 88.90 & 12 & 88.98 & 12 & 88.72 & 12 & 89.10 & 12\\
DINOv2-S/14 & 88.28 & 13 & 88.08 & 13 & 87.66 & 13 & 88.22 & 13\\
DINO-B/16 & 86.02 & 14 & 86.44 & 14 & 86.30 & 14 & 86.70 & 14\\
CLIP-B/32 & 85.76 & 15 & 85.48 & 15 & 85.16 & 15 & 85.42 & 15\\
DINO-S/16 & 84.36 & 16 & 83.72 & 18 & 82.94 & 18 & 83.46 & 18\\
MoCo-v3-B/16 & 83.92 & 17 & 85.08 & 16 & 84.70 & 16 & 85.30 & 16\\
ResNet-18 & 81.78 & 18 & 80.98 & 19 & 80.40 & 19 & 81.04 & 19\\
I-JEPA-H/14 & 80.86 & 19 & 84.58 & 17 & 84.04 & 17 & 84.90 & 17\\
MoCo-v2-R50 & 77.70 & 20 & 79.58 & 20 & 79.12 & 20 & 79.30 & 21\\
MAE-L/16 & 74.54 & 21 & 78.86 & 21 & 77.64 & 21 & 79.54 & 20\\
MAE-H/14 & 73.58 & 22 & 76.14 & 22 & 75.08 & 22 & 77.78 & 22\\
SimCLR-R50 & 73.54 & 23 & 75.68 & 23 & 75.04 & 23 & 75.58 & 23\\
MAE-B/16 & 63.38 & 24 & 68.06 & 24 & 66.62 & 24 & 68.66 & 24\\
\bottomrule\end{tabular*}\par}
\medskip\noindent\textbf{ImageNet-1K}\par\smallskip{\small\renewcommand{\arraystretch}{0.90}\noindent\begin{tabular*}{\linewidth}{@{\extracolsep{\fill}}lrrrrrrrr@{}}\toprule Encoder & LP & Rank & Ridge & Rank & RP & Rank & EP & Rank\\\midrule
ConvNeXt-B & 82.434 & \textcolor{win}{\textbf{1}} & 82.930 & \textcolor{win}{\textbf{1}} & 82.990 & \textcolor{win}{\textbf{1}} & 82.874 & \textcolor{win}{\textbf{1}}\\
Swin-B & 82.026 & \textcolor{win}{\textbf{2}} & 82.458 & \textcolor{win}{\textbf{2}} & 82.626 & \textcolor{win}{\textbf{2}} & 82.786 & \textcolor{win}{\textbf{2}}\\
ConvNeXt-T & 79.868 & \textcolor{win}{\textbf{3}} & 80.390 & \textcolor{win}{\textbf{3}} & 80.792 & \textcolor{win}{\textbf{3}} & 80.652 & \textcolor{win}{\textbf{3}}\\
ViT-B/16 & 79.656 & 4 & 79.522 & 4 & 79.826 & 4 & 79.924 & 4\\
DINOv2-L/14 & 79.530 & 5 & 77.480 & 8 & 77.686 & 8 & 77.378 & 8\\
ViT-L/16 & 79.092 & 6 & 79.114 & 6 & 79.102 & 5 & 79.214 & 7\\
Swin-T & 78.900 & 7 & 78.408 & 7 & 79.014 & 7 & 79.220 & 6\\
ResNet-101 & 78.890 & 8 & 79.156 & 5 & 79.088 & 6 & 79.472 & 5\\
DINOv2-B/14 & 77.146 & 9 & 73.624 & 10 & 74.146 & 10 & 73.962 & 10\\
ResNet-50 & 76.334 & 10 & 75.990 & 9 & 76.170 & 9 & 76.780 & 9\\
CLIP-L/14 & 75.884 & 11 & 72.134 & 11 & 71.070 & 11 & 70.814 & 11\\
DINOv2-S/14 & 71.296 & 12 & 64.850 & 13 & 64.816 & 13 & 65.108 & 13\\
CLIP-B/16 & 69.264 & 13 & 62.422 & 17 & 61.230 & 18 & 57.406 & 17\\
DINO-B/16 & 68.902 & 14 & 64.180 & 14 & 64.566 & 14 & 64.076 & 14\\
DINO-S/16 & 65.980 & 15 & 61.336 & 18 & 61.538 & 16 & 61.264 & 15\\
I-JEPA-H/14 & 65.970 & 16 & 68.646 & 12 & 68.350 & 12 & 66.148 & 12\\
MoCo-v3-B/16 & 65.314 & 17 & 63.160 & 16 & 62.770 & 15 & 54.556 & 18\\
CLIP-B/32 & 63.502 & 18 & 55.582 & 21 & 55.422 & 21 & 52.070 & 21\\
ResNet-18 & 61.848 & 19 & 56.140 & 20 & 56.818 & 20 & 53.802 & 19\\
MAE-H/14 & 54.476 & 20 & 63.264 & 15 & 61.336 & 17 & 58.286 & 16\\
MoCo-v2-R50 & 54.282 & 21 & 53.576 & 22 & 54.162 & 22 & 52.726 & 20\\
MAE-L/16 & 53.586 & 22 & 59.980 & 19 & 57.914 & 19 & 49.610 & 22\\
SimCLR-R50 & 49.262 & 23 & 48.054 & 23 & 48.566 & 23 & 48.832 & 23\\
MAE-B/16 & 40.500 & 24 & 42.662 & 24 & 41.464 & 24 & 31.356 & 24\\
\bottomrule\end{tabular*}\par}

\end{document}